\documentclass[journal,twoside,web]{ieeecolor}
\usepackage{generic}
\usepackage{cite}
\usepackage{amsmath,amssymb,amsfonts}
\usepackage{algorithmic}
\usepackage{graphicx}
\usepackage{algorithm}
\usepackage{hyperref}
\usepackage{textcomp}

\usepackage{placeins}

\usepackage{subcaption}
\usepackage{booktabs}
\let\labelindent\relax
\usepackage{enumitem}
\def\BibTeX{{\rm B\kern-.05em{\sc i\kern-.025em b}\kern-.08emT\kern-.1667em\lower.7ex\hbox{E}\kern-.125emX}}
\begin{document}
\title{Causality-Adjusted Data Augmentation for Domain Continual Medical Image Segmentation}

\author{Zhanshi Zhu, Qing Dong, Gongning Luo, \IEEEmembership{Member, IEEE}, Wei Wang, \IEEEmembership{Member, IEEE}, Suyu Dong, Kuanquan Wang, \IEEEmembership{Senior Member, IEEE}, Ye Tian, Guohua Wang, Shuo Li, \IEEEmembership{Senior Member, IEEE}%
	\thanks{This work was supported by the National Natural Science Foundation of China under Grants 62372135, 62272135, and 62202092, by the Key Research \& Development Program of Heilongjiang Province under Grant 2023X01A08, and by the Science and Technology Innovation Committee of Shenzhen Municipality under Grant JCYJ20210324131800002. \emph{(Corresponding author: Gongning Luo.)}}%
	\thanks{Zhanshi Zhu, Gongning Luo, and Kuanquan Wang are with the Faculty of Computing, Harbin Institute of Technology, Harbin, China (e-mail: zhu\_zhanshi@stu.hit.edu.cn; luogongning@hit.edu.cn; wangkq@hit.edu.cn). Qing Dong is with the Department of Thoracic Surgery, No. 4 Affiliated Hospital, Harbin Medical University, Harbin, China (e-mail: dongqing@hrbmu.edu.cn). Wei Wang is with the Faculty of Computing, Harbin Institute of Technology, Shenzhen, China (e-mail: wangwei2019@hit.edu.cn). Suyu Dong and Guohua Wang are with the College of Computer and Control Engineering, Northeast Forestry University, Harbin, China (e-mail: dongsuyu@nefu.edu.cn; ghwang@nefu.edu.cn). Ye Tian is with the Department of Cardiology, No. 1 Affiliated Hospital, Harbin Medical University, Harbin, China (e-mail: yetian@ems.hrbmu.edu.cn). Shuo Li is with the Department of Biomedical Engineering and Computer and Data Science, Case Western Reserve University, OH, USA (e-mail: shuo.li11@case.edu).}%
}

\maketitle

\begin{abstract}
In domain continual medical image segmentation, distillation-based methods mitigate catastrophic forgetting by continuously reviewing old knowledge. However, these approaches often exhibit biases towards both new and old knowledge simultaneously due to confounding factors, which can undermine segmentation performance. To address these biases, we propose the Causality-Adjusted Data Augmentation (CauAug) framework, introducing a novel causal intervention strategy called the Texture-Domain Adjustment Hybrid-Scheme (TDAHS) alongside two causality-targeted data augmentation approaches: the Cross Kernel Network (CKNet) and the Fourier Transformer Generator (FTGen).
(1) TDAHS establishes a domain-continual causal model that accounts for two types of knowledge biases by identifying irrelevant local textures (L) and domain-specific features (D) as confounders. It introduces a hybrid causal intervention that combines traditional confounder elimination with a proposed replacement approach to better adapt to domain shifts, thereby promoting causal segmentation.
(2) CKNet eliminates confounder L to reduce biases in new knowledge absorption. It decreases reliance on local textures in input images, forcing the model to focus on relevant anatomical structures and thus improving generalization.
(3) FTGen causally intervenes on confounder D by selectively replacing it to alleviate biases that impact old knowledge retention. It restores domain-specific features in images, aiding in the comprehensive distillation of old knowledge.
Our experiments show that CauAug significantly mitigates catastrophic forgetting and surpasses existing methods in various medical image segmentation tasks. The implementation code is publicly available at: \url{https://github.com/PerceptionComputingLab/CauAug_DCMIS}.%

\end{abstract}


\section{Introduction}

\begin{figure}[!t]
	\centering
	\includegraphics[width=\linewidth]{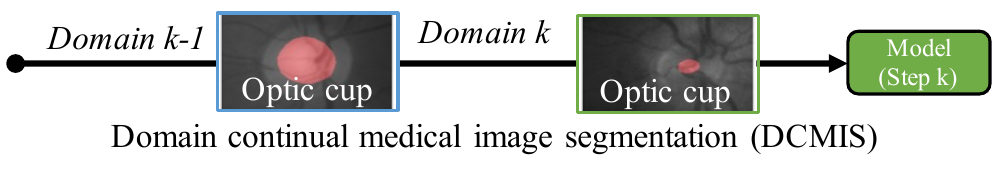}
	\caption{
		DCMIS is challenged by catastrophic forgetting, which causes performance to degrade when adapting to new domains.
	}
	\label{catastrophic_forgetting}
\end{figure}

Domain continual medical image segmentation (DCMIS) is essential for maintaining segmentation performance as new domains emerge, characterized by varied imaging protocols (Fig. \ref{catastrophic_forgetting}) \cite{zhu2024boosting}. Unlike static training, continual segmentation enables rapid adaptation to new data without full retraining, supporting privacy and storage needs in real-world scenarios such as imaging device upgrades \cite{pianykh2020continuous, gonzalez2020wrong}. However, this process suffers from catastrophic forgetting: as models learn new domains, knowledge from previous domains is often overwritten, posing significant risks in clinical settings where accurate segmentation of anatomical structures is crucial \cite{mccloskey1989catastrophic}. Distillation-based methods mitigate forgetting by transferring old knowledge into the updated model via pseudo-labels, merging new information from true labels with retained knowledge from earlier domains \cite{hinton2015distilling, li2020continual}. During the prediction phase, the updated model processes incoming medical images to infer segmentation results.

\begin{figure*}[h]
	\centering
	\includegraphics[width=\linewidth]{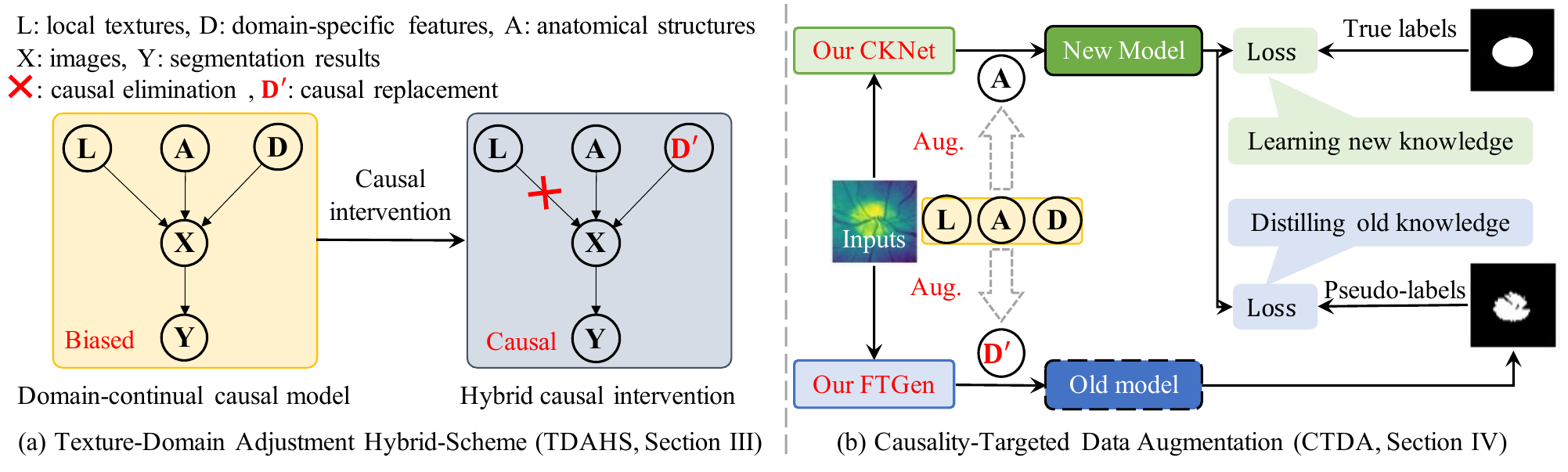}
	\caption{
		The Causality-Adjusted Data Augmentation framework (CauAug) comprises a novel causal analysis approach, TDAHS, and the causal data augmentation named CTDA. (a) TDAHS establishes a domain-continual causal model to account for segmentation biases by identifying specific confounders. It integrates a hybrid causal intervention strategy, combining confounder replacement and elimination strategies, to adapt to domain shifts and enhance the causal segmentation of relevant anatomical structures. (b) CTDA implements these causal interventions set by TDAHS through the Cross Kernel Network (CKNet) and the Fourier Transformer Generator (FTGen). These guide the model to concentrate on relevant anatomical structures (A) and review corrected domain-specific old knowledge ($D'$), thereby mitigating biases in both types of knowledge. 
	}
	\label{CauAug}
\end{figure*}

\begin{figure}[!h]
	\centering
	\includegraphics[width=\linewidth]{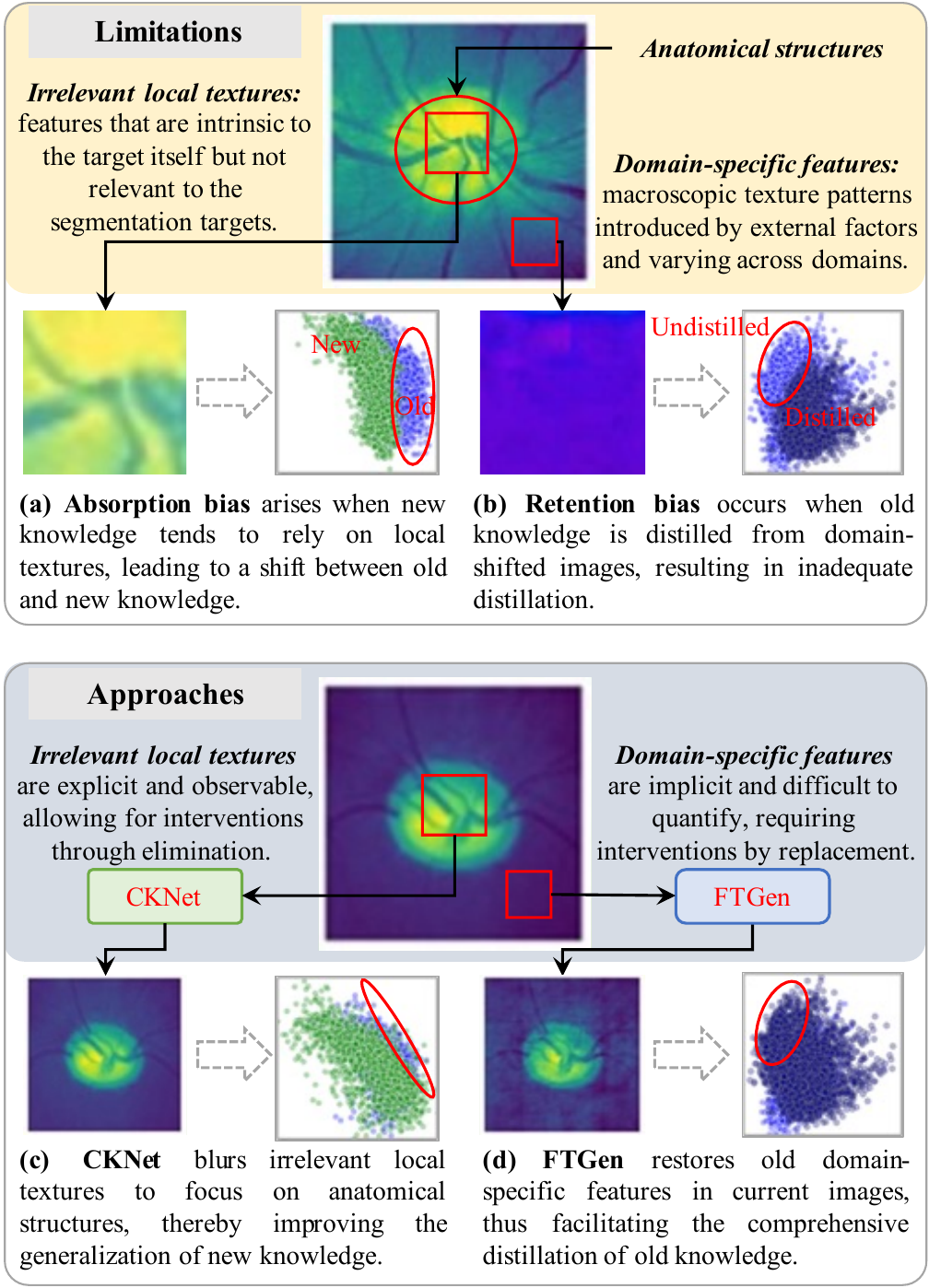}
	\caption{
		CauAug addresses biases in existing distillation-based methods: the CKNet reduces absorption bias when learning new knowledge, while the FTGen alleviates retention bias during old knowledge distillation.
	}
	\label{contributions}
\end{figure}

However, existing distillation-based methods overlook spurious correlations in medical images \cite{cermelli2020modeling, douillard2021plop, yang2022uncertainty}—statistical associations without causal links \cite{qu2024causality}. In practice, segmentation outcomes should be causally determined by anatomical structures \cite{castro2020causality}, but models often learn from non-causal confounders, introducing bias.
First, absorption bias (Fig. \ref{contributions} (a)) arises when models over-rely on irrelevant local textures—features intrinsic to the target itself, such as blood vessels in retinal images. These textures are not directly related to the anatomical boundaries of interest, but the model’s dependence on them can lead to misclassification, especially when objects with similar textures have different shapes \cite{geirhos2018imagenet, li2024emergence}. 
Second, retention bias (Fig. \ref{contributions} (b)) occurs when distillation fails to address domain shifts resulting from changes in domain-specific features—attributes introduced by external factors like imaging devices or acquisition protocols. As these features vary between domains, the domain-shifted images or generated data used for knowledge retention may not accurately capture previous knowledge, leading to biased distillation \cite{tang2023distribution, wang2022continual}. 
In conclusion, local textures and domain-specific features serve as confounders that introduce knowledge biases, while causal targets are anatomical structures relevant to segmentation.

\begingroup
\renewcommand{\thefootnote}{}
\footnotetext{
	\copyright~2025 IEEE.
	Personal use of this material is permitted.
	Permission from IEEE must be obtained for all other
	uses, in any current or future media, including
	reprinting/republishing this material for advertising
	or promotional purposes, creating new collective works,
	for resale or redistribution to servers or lists,
	or reuse of any copyrighted component of this work
	in other works.
	
	The final published version is available in
	IEEE Journal of Biomedical and Health Informatics,
	vol. 30, no. 2, pp. 1429--1442, 2026.
	DOI: \url{https://doi.org/10.1109/JBHI.2025.3584068}.
}
\endgroup

\textbf{Motivation:}
To mitigate knowledge biases caused by spurious correlations in distillation-based domain continual segmentation, we propose the Causality-Adjusted Data Augmentation (CauAug) framework (Fig. \ref{CauAug}). By leveraging causal analysis and targeted data augmentation, CauAug enhances the generalization of new knowledge and facilitates more comprehensive distillation of old knowledge.

The Texture-Domain Adjustment Hybrid-Scheme (TDAHS) (Fig. \ref{CauAug} (a)) is a causal analytical approach designed to control variable relationships in domain continual segmentation and manage cross-domain variations while preserving anatomical consistency \cite{castro2020causality}. TDAHS introduces a domain-continual causal model that explicitly identifies irrelevant local textures and domain-specific features as confounders, while treating anatomical structures as the true causal targets. This model clarifies how both absorption and retention biases impact segmentation outcomes.
TDAHS implements a hybrid causal intervention strategy, integrating traditional confounder elimination \cite{ouyang2022causality} with a novel replacement approach. To address absorption bias, confounders from irrelevant local textures are eliminated, enhancing the generalization of new knowledge. For retention bias, domain-specific confounders are replaced to retain old knowledge and ensure consistent performance across domains. Compared to previous work \cite{zhu2024boosting} on old knowledge extraction, TDAHS addresses biases affecting both new knowledge acquisition and old knowledge retention.

Building on the causal foundation established by TDAHS, Causality-Targeted Data Augmentation (CTDA) (Fig. \ref{CauAug} (b)) is proposed to mitigate confounding effects and correct biases in the learning process \cite{ilse2021selecting, ouyang2022causality}. Within the distillation-based framework, it integrates two causality-targeted data augmentation strategies. To reduce new knowledge absorption bias via causal elimination (Fig. \ref{contributions} (c)), CKNet blurs local textures, compelling the model to focus on primary anatomical structures, thereby enhancing knowledge generalization. To alleviate old knowledge retention bias through causal replacement (Fig. \ref{contributions} (d)), FTGen effectively integrates domain-specific features from previous datasets into current images, facilitating a more comprehensive distillation of old knowledge. These interventions are applied in a hybrid manner: local textures, being explicit and observable confounders, are readily eliminated, while domain-specific features, being implicit and difficult to quantify, are addressed through replacement. Contributions are summarized:

$\bullet$
Our CauAug is the first to introduce causal interventions into distillation-based domain continual medical image segmentation and explicitly mitigate knowledge biases caused by spurious correlations through causality-adjusted augmentation.

$\bullet$ 
The TDAHS establishes a novel domain-continual causal model to identify critical confounders, and proposes a hybrid causal intervention (elimination and replacement) to control them effectively.

$\bullet$
Two novel methods implement this TDAHS:
(1) CKNet: a cross-convolution network that uses random kernels to blur irrelevant local textures, focusing segmentation on stable anatomical structures.
(2) FTGen: a Fourier-based method that selectively reconstructs domain-specific features from previous domains, enhancing comprehensive knowledge retention.

$\bullet$
Extensive experiments on four public benchmarks demonstrate our method’s superiority over state-of-the-art continual learning approaches.

\section{Related Work}
\subsection{Continual Learning}

Although continual learning methods are widely applied in medical image analysis, their application in domain continual segmentation remains limited. Most research focuses on medical image classification \cite{yang2021continual, bayasi2021culprit, ayromlou_class_2022, derakhshani_lifelonger_2022}. Unlike classification, segmentation requires delineating specific structures or regions at the pixel level, demanding greater precision \cite{liu2022glioma, zhu2023brain, zhu2024brain, liu2024rethinking,you2022incremental,you2023bootstrapping,you2023rethinking,you2023action++,you2023implicit,zhao2024guidednet,jiang2022one}. Replay- or regularization-based methods often require additional storage or rely on regularization constraints, which may compromise either privacy protection or learning capability \cite{perkonigg2021dynamic, li_domain_incremental_2023, zhang2021comprehensive, ozgun2020importance}. Prompt-based continual learning typically leverages large-scale transformer architectures and extensive pretraining \cite{wang2022learning}. Existing knowledge distillation-based methods primarily target catastrophic forgetting in class-incremental segmentation \cite{cermelli2020modeling, douillard2021plop}, where segmentation targets constantly change, making them less suitable for domain continual segmentation with consistent targets.

Recent advances shift from balancing stability and plasticity to promoting model generalization, aiming to retain old knowledge while acquiring new skills \cite{pham2021dualnet, cha2021co2l, wang2022coscl, wang2024comprehensive}. Trade-off methods like replay and regularization can limit flexibility \cite{shin2017continual, wu2018memory, sun2019lamol, kirkpatrick2017overcoming, aljundi2018memory, zenke2017continual}. In contrast, generalization-based strategies are preferred. Our CauAug framework addresses catastrophic forgetting in domain continual segmentation by simultaneously improving new knowledge generalization and comprehensive old knowledge retention, functioning as a generalization-based rather than trade-off approach \cite{li2017learning, dhar2019learning}.

\subsection{Causality in Deep Learning}

Causality has recently enhanced computer vision methods and model explainability \cite{qi2020two, yang2021causal, zhang2020causal}, but its use in continual learning for medical imaging remains limited. Existing work mainly targets generalization and semi-supervised learning, leaving room for innovation \cite{chen2022c,ouyang2022causality,nie2023chest,ma2025trusted}.

Causal intervention employs a "do" operation to establish interventional distributions, such as \(p(Y \mid do(X))\), which considers the distribution of \(Y\) given an intervention on \(X\), reflecting \(X\)'s direct impact on \(Y\). Unlike traditional conditional distributions like \(p(Y \mid X)\) that only reflect correlations observed in data, the \(do\) operation models the effects of specific interventions \cite{castro2020causality}. This distinction is crucial in identifying confounder-induced changes in medical image segmentation. Causal intervention enhances model predictability and provides a deeper understanding of disease characteristics. Inspired by causality, we introduce causal reasoning into domain continual medical image segmentation, enabling models to discern causal relationships and mitigate confounders.

Causal interventions in medical image analysis can be implemented either at the input stage or within the model's internal processing. For instance, \cite{ouyang2022causality} employs image augmentation techniques at the input stage, using random linear intensity transformations to simulate domain shifts, thereby promoting generalization across unseen domains by encouraging learning of robust and domain-independent features. Conversely, \cite{qu2024causality} introduces interventions after image encoding, combining continuous image generation, texture diversification, and Monte Carlo sampling to recalibrate the model's internal representations so they align more closely with causal features, enhancing robustness under varied medical imaging conditions. However, these strategies face challenges in achieving comprehensive interventions: image augmentation may not fully encapsulate the complexity of real-world domain shifts, and the efficacy of internal processing interventions depends heavily on the model’s ability to accurately distinguish between causal and non-causal features.

Our hybrid causal intervention strategy combines confounder removal and replacement, tailored for cross-domain medical image segmentation. The proposed causal augmentation approaches increase flexibility, interpretability, and is less dependent on model architecture \cite{ilse2021selecting, ouyang2022causality}.

\begin{figure*}[t]
	\centering
	\includegraphics[width=\linewidth]{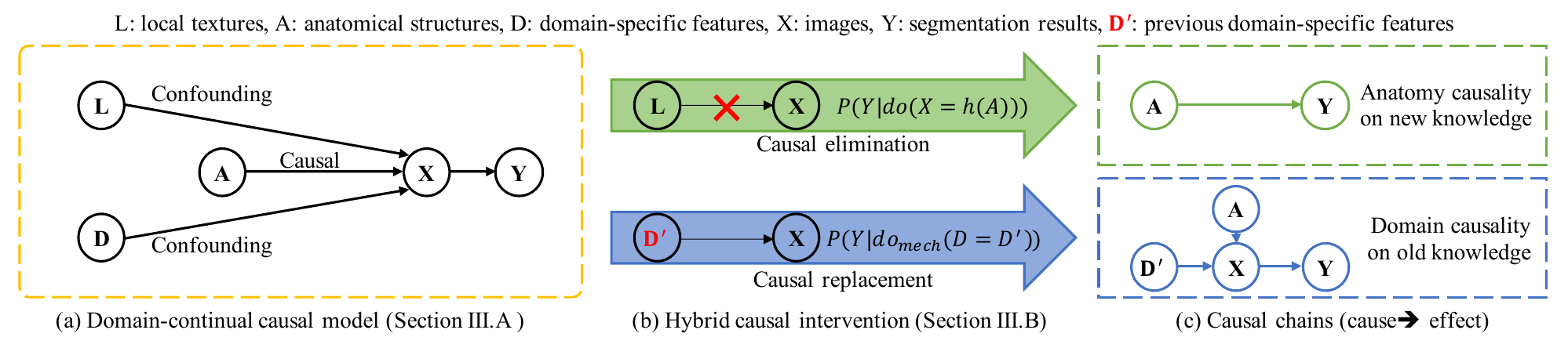}
	\caption{
		The Texture-Domain Adjustment Hybrid-Scheme (TDAHS) provides a causal framework for identifying and managing confounders in domain continual medical image segmentation, facilitating insights into and control over segmentation biases. Two causal chains represent distinct pathways of causal influence: \textit{anatomy causality} and \textit{domain causality}.
	}
	\label{causality}
	
\end{figure*}

\section{Texture-Domain Adjustment Hybrid-Scheme}

The Texture-Domain Adjustment Hybrid-Scheme (TDAHS, Fig. \ref{causality}) provides the theoretical basis for our CauAug framework, modeling and controlling confounders in domain-continual medical image segmentation. TDAHS proposes a domain-continual causal model to analyze causal relationships under continual domain shifts, along with a novel hybrid causal intervention combining confounder elimination and replacement strategies. These interventions define specific causal pathways for new knowledge integration and old knowledge retention, laying the groundwork for causality-targeted data augmentation methods described later.

\subsection{Domain-Continual Causal Model for Causal Analysis}

The proposed domain-continual causal model (Fig. \ref{causality}(a)) addresses medical image segmentation challenges arising from continual domain shifts, capturing key factors that influence the segmentation process. This model integrates and extends causal diagrams from previous works \cite{castro2020causality, qu2024causality}, establishing a robust foundation for our causal interventions.  It identifies five variables: anatomical structures ($A \sim p(A)$), domain-specific features ($D \sim p(D)$), local textures ($L \sim p(L)$), medical images ($X = g(A,D,L)$), and segmentation results ($Y = f(X)$). Its joint distribution factorizes as $p(a,d,l,x,y) = p(a)\,p(d)\,p(l)\,p(x\mid a,d,l)\,p(y\mid x)$. Key insights include: 

	$\bullet$ \textit{Anatomical Structures ($A \Rightarrow X$)}: Physiological features that truly determine segmentation targets.
	
	$\bullet$ \textit{Local Textures ($L \Rightarrow X$)}: Pixel-level variations intrinsic to the target but not representative of anatomy, misleading the model.
	
	$\bullet$ \textit{Domain-Specific Features ($D \Rightarrow X$)}: Macroscopic image characteristics (e.g.\ device resolution) that vary by domain, inducing domain shift.

	$\bullet$ \textit{Identification of Confounders}: 
	Both $L$ and $D$ satisfy our broader notion of confounders—that is, any upstream variable that induces bias in the empirical risk $p(Y\mid X)$ during training—because they each influence $X$ and correlate with $Y$ without being true causal drivers. Specifically, local textures ($L$) introduce spurious pixel-level cues unrelated to anatomical structure, causing absorption bias by leading the model to focus on irrelevant details. In contrast, domain-specific features ($D$) are dataset-level variations (e.g., imaging device characteristics) that alter the appearance of the same anatomy across domains, resulting in retention bias by distorting the current or synthesized data. Consequently, training solely on
	\[
	P(Y\mid X)= \sum_{a,d,l}p\bigl(y \mid x\bigr)\,p\bigl(a,d,l \mid x\bigr)
	\]
	allows $D$ and $L$ to confound the gradient, which motivates the causal interventions defined below.

\subsection{Hybrid Causal Intervention for Causal Chains}
	
Our hybrid causal intervention (Fig. \ref{causality}b) addresses the two identified confounders—explicit local textures ($L$) and implicit domain features ($D$)—via two complementary operations.

	$\bullet$ \textit{Causal Elimination for Learning New Knowledge:}  
	We sever the edge $L \rightarrow X$ by enforcing a canonical rendering $X = h(A)$—a texture-agnostic template—via the intervention $\operatorname{do}(X = h(A))$.
	By rule~1 of do-calculus,
	\[
	P\bigl(Y\,\bigl|\,\operatorname{do}(X=h(A))\bigr)
	=\!\!\sum_{a'}p(a')\,p\!\bigl(y \mid X = h(a')\bigr),
	\]
	thus isolating the pure anatomical effect and blocking absorption bias introduced by $L$.
	
	$\bullet$ \textit{Causal Replacement for Distilling Old Knowledge:}  
	To mitigate {retention bias}, we apply a {mechanism-level soft intervention}  \cite{correa2020general} that freezes the domain at its previous value $D'$, leaving other mechanisms intact:
	\[
	X \;=\; g\!\bigl(A,\,D',\,L\bigr),
	\quad
	\operatorname{do}_{\text{mech}}\!(D=D').
	\]
	The resulting causal effect is
	\[
	P\!\bigl(Y \mid \operatorname{do}_{\text{mech}}(D=D')\bigr)
	=\!\!\sum_{a,l}p(a)\,p(l)\,%
	p\!\bigl(y \mid X = g(a,D',l)\bigr),
	\]
	where $g(a,D',l)$ synthesizes an image that combines current anatomy and texture with the frozen domain characteristics, thereby retaining old-domain knowledge without altering other structural equations.

These two operations—eliminating $L$ and replacing $D$—leave all other causal mechanisms in the SCM unchanged, providing a principled foundation for our causality-targeted data augmentation. 
As illustrated in Fig. \ref{causality} (c), two primary causal chains are defined for distinct learning objectives: (1) Anatomy causality, where anatomical structures $A$ influence segmentation $Y$, and (2) Domain causality, where domain-specific features $D$ impact segmentation $Y$.

\begin{figure*}[t]
	\centering
	\includegraphics[width=\linewidth]{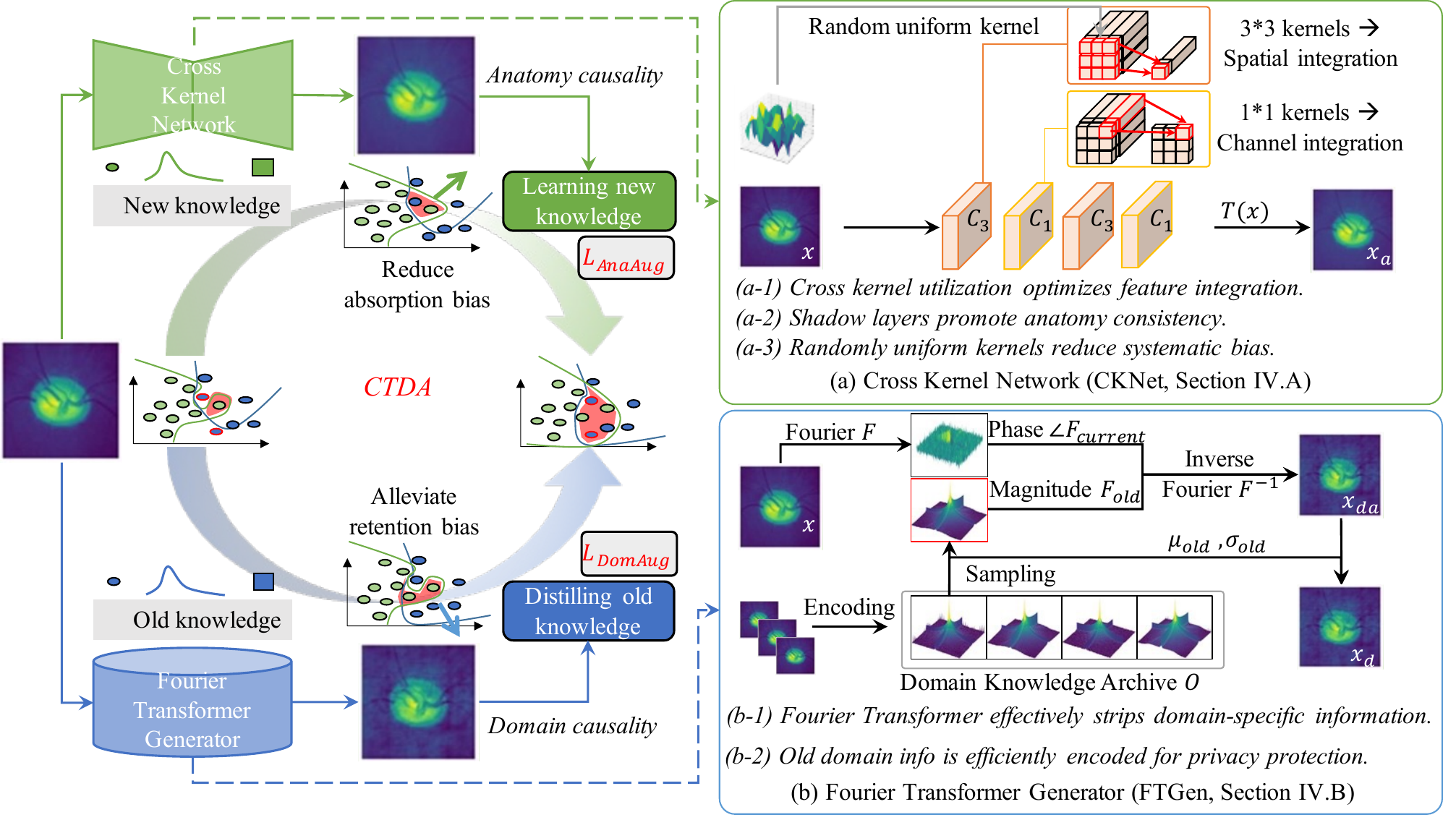}
	\caption{
		Causality-Targeted Data Augmentation mitigates biases in both new knowledge absorption and old knowledge retention:
		(a) CKNet blurs irrelevant local textures, enhancing generalization during new knowledge learning;
		(b) FTGen reconstructs domain-specific features, improving the comprehensiveness of old knowledge distillation.
	}
	\label{framework}
\end{figure*}

\section{Causality-Targeted Data Augmentation}

Building on the theoretical foundation of TDAHS, we propose two Causality-Targeted Data Augmentation (CTDA) approaches (Fig. \ref{framework}) to mitigate biases in learning new knowledge and retaining old knowledge: the Cross Kernel Network (CKNet) and the Fourier Transformer Generator (FTGen). These approaches directly intervene in identified confounders in the domain-continual causal model, enhancing the model's adaptability to domain shifts. The two data augmentation methods are unified by the CauAug loss function, which embodies the hybrid causal intervention defined by TDAHS.

\begin{equation}
	\centering
	L_{CauAug} = L_{AnaAug} + \lambda L_{DomAug}
	\label{total}
\end{equation}
\(L_{AnaAug}\) represents the loss associated with \textit{anatomy causality} ($P\bigl(Y\,\bigl|\,\operatorname{do}(X=h(A))\bigr)$), which is directly targeted by CKNet. CKNet reduces the influence of irrelevant local textures, enabling the model to focus on essential anatomical features, which is crucial for acquiring new knowledge across diverse medical imaging scenarios. This alignment with anatomical consistency helps reduce absorption biases during the learning process. Meanwhile, \(L_{DomAug}\) focuses on \textit{domain causality} ($P\!\bigl(Y \mid \operatorname{do}_{\text{mech}}(D=D')\bigr)$), the primary function of FTGen. FTGen integrates the domain-specific features of old domains into current images, ensuring comprehensive distillation of old knowledge. Using FTGen-augmented images during distillation helps alleviate retention bias in domain continual learning. 
Inference applies no data augmentation (CKNet or FTGen) on any domain, ensuring consistent results across runs.

The domain continual medical image segmentation is partitioned into a series of \(K\) supervised learning tasks, indexed by \(k \in \{1, \ldots, K\}\). Input medical images \(x^k \in X^k\) and their corresponding ground truth labels \(y^k \in Y^k\) are drawn from the dataset domain \(D^k\). The model \(f_\theta\), parameterized by \(\theta\), learns each domain \(D^k\) sequentially. At learning step \(k\), the model previously trained at step \(k-1\) is cloned and designated as \(f_\theta^{k-1}\), while the new model \(f_\theta^k\), whose parameters are initialized from \(f_\theta^{k-1}\), is trained on the domain \(D^k\). Domain continual medical image segmentation aims for the model \(f_\theta\) to perform well on the \(K\) datasets after sequential training.

\subsection{CKNet for Generalization of New Knowledge}

The CKNet (Fig. \ref{framework}(a)) reduces absorption bias by reinforcing anatomy causality. It addresses the challenge posed by irrelevant local textures, which TDAHS identifies as critical confounders in the learning process. These textures can mislead the model by emphasizing non-causal visual cues. CKNet uniformly blurs these textures, directing the model’s focus toward essential anatomical structures and ensuring learning is grounded in features that remain relevant across varied imaging conditions. This process reduces the impact of non-causal variables, enhancing generalization and reducing bias. To approximate $P\bigl(Y\,\bigl|\,\operatorname{do}(X=h(A))\bigr)$, the anatomy causality loss function used by CKNet is defined:

\begin{equation}
	\centering
	L_{AnaAug} = L_{Dice}(y, f^{k}(x_a)) + L_{ce}(y, f^{k}(x_a))
	\label{AnaAug}
\end{equation}
where CKNet \(T\) augments the image \(x\) to produce \(x_a\). A combination of cross-entropy  \(L_{ce}\) and Dice losses \(L_{Dice}\) enhance both pixel-level and semantic understanding.

CKNet uses randomly initialized kernels from a uniform distribution to smooth local texture features in medical images, guiding the model to focus more robustly on anatomical structures. CKNet is training-free, requiring no additional data or fine-tuning. It is deliberately designed as a shallow network with limited layers to prevent excessive blurring and preserve anatomical consistency with the original image \cite{ouyang2022causality}. The network consists of four convolutional layers with LeakyReLU activations. It uses two kernel sizes: \(3 \times 3\) for local spatial integration and \(1 \times 1\) for channel dimension integration. These sizes are cross-utilized to optimize feature integration, effectively smoothing texture information. The CKNet \(T\) is defined by the following operations:
\begin{equation} 
	\centering x_a = T(x) = C_1(C_3(C_1(C_3(x)))) 
	\label{intensity_net_g3} 
\end{equation} 
where \(C_i(x)\) denotes a convolution with kernel size  \(i\), followed by a LeakyReLU activation.

Although blurring local textures may impact some anatomical and domain-specific features, this effect is controlled and minimal. The network’s smaller receptive fields and limited layers minimize its influence on larger-scale features like anatomical structures. 
Additionally, the random kernels are constrained within the range [0, 1], which prevents the introduction of significant systematic bias. This ensures minimal disruption to the overall domain-specific features.

\textbf{Summary of Advantages}. CKNet applies uniform smoothing across all local texture features without additional training, ensuring no particular region or texture is disproportionately affected. This equal smoothing on the entire image helps the model maintain a consistent focus on significant anatomical structures. As a result, it significantly reduces absorption bias and enhances the generalization of new knowledge.

\subsection{FTGen for Comprehensiveness of Old Knowledge}

The FTGen (Fig. \ref{framework}(b)) alleviates retention bias in the distillation of old knowledge by following domain causality. FTGen augments images by integrating old domain-specific features into current data. This aligns with TDAHS’s goal of replacing harmful confounders with beneficial oness, enhancing the comprehensiveness of distilled old knowledge. FTGen selectively intervenes in domain-specific features using the Fourier transform, capturing domain information effectively without requiring additional training \cite{yang2020fda}. 
Frequency-domain interventions manipulate texture statistics while preserving fine anatomical structures \cite{yu2024analysis}. 
The augmentation process is defined as follows:
\begin{equation}
	x_{da} = F^{-1}\left(|F_{old}(u, v)| e^{i \cdot \angle F_{current}(u, v)}\right)
\end{equation}
where \(x_{da}\) is the augmented image, and \(F^{-1}\) is the inverse Fourier transform that combines the old magnitude \( |F_{old}(u, v)| \) with the current phase \( \angle F_{current}(u, v) \). The Fourier transform \( F(u, v) \) is defined by:
\begin{equation}
	F(u, v) = \sum_{m=0}^{M-1} \sum_{n=0}^{N-1} f(m, n) e^{-i 2\pi \left(\frac{um}{M} + \frac{vn}{N}\right)}
\end{equation}
where \( f(m, n) \) is the pixel intensity at spatial coordinates \( (m, n) \), and \( F(u, v) \) is the complex frequency component at coordinates \( (u, v) \). 
FTGen utilizes magnitude and phase information from the Fourier components to integrate old domain-specific features with current images \cite{xu2025fr2seg}:
\begin{itemize}
	\item \textit{Magnitude and Domain:} The magnitude component \( |F(u, v)| \) captures the intensity and texture distribution across the image, revealing macroscopic texture patterns essential for domain representation.

	\item \textit{Phase and Anatomy:} The phase component \( \angle F(u, v) \) maintains the spatial layout of anatomical structures' position and orientation, which is critical for recognizing and interpreting semantics in medical images.
\end{itemize}

To ensure the augmented images match the statistical properties of the old domain, FTGen adjusts using the mean (\( \mu_{old} \)) and variance (\( \sigma_{old} \)) from the old domain:
\begin{equation}
	x_d(m, n) = \mu_{old} + \sigma_{old} \cdot \frac{x_{da}(m, n) - \mu_{current}}{\sigma_{current}}
\end{equation}
where \( x_d(m, n) \) represents the pixel values of the generated image at coordinates \( (m, n) \), and \( \mu_{current} \) and \( \sigma_{current} \) are the mean and variance of the current image data. 
While the amplitude captures texture and intensity from the old domain, the phase—preserved from the current image—may retain local statistical traits, potentially introducing bias into the augmented image.
To correct this, FTGen normalizes \(x_{da}\) to remove the statistical influence of the current domain and then maps it back to the old domain’s distribution.

To maximize the diversity of characteristics, FTGen uniformly samples statistical properties from past domains stored in the Domain Knowledge Archive  \( O \):
\begin{equation}
	\begin{aligned}
		( |F_{old}(u, v)|, \mu_{old},  \sigma_{old})  = & \text{ Select } o_i \text{ from } O, \\
		\text{where } i & \sim \text{Uniform}(1, k-1)
	\end{aligned}
\end{equation}
This archive  \( O \) stores aggregated statistical data from past domains, enhancing storage efficiency and addressing privacy concerns by retaining only statistical representations. Specifically, the archive is defined as \( O = \{o_i=(|F_i(u, v)|, \mu_i, \sigma_i), i = 1, 2, 3, \ldots\, k-1\}\), where: 
\begin{itemize}
	\item \( |F_i(u, v)| \): averaged magnitude map of the i-th domain.
	\item \( \mu_i \): mean intensity of the i-th domain.
	\item \( \sigma_i \): averaged variance of intensity of the i-th domain.
\end{itemize}
At each learning step \(k\), the magnitude component \( |F(u, v)| \) is computed by applying the Fourier transform to all images in the current dataset. We also compute the mean \( \mu \) and variance \( \sigma \)  of pixel intensities across all images. Averaging these values across the dataset yields the domain-specific statistical representations used in FTGen.

After generating augmented images with FTGen, we apply a domain causality loss function to address retention bias in old knowledge distillation. This corresponds to the intervention $x_{D'} = g(a,D',l)$ defined in our causal replacement intervention. This function enables dual distillation on current and augmented images:
\begin{equation}
	\centering
	L_{DomAug} = L_{kd}(f^{k-1}(x), f^{k}(x)) + L_{kda}(f^{k-1}(x_d), f^{k}(x_d))
	\label{DomAug}
\end{equation}
where \(L_{kd}\) and \(L_{kda}\) are based on the same distillation principles, but operate on different inputs to fulfill distinct objectives. The \(L_{kd}\) term distills knowledge from current images \(x\), ensuring stability and avoiding distortion from potentially unrealistic textures in augmented pseudo-images \(x_d\). The \(L_{kda}\) is applied to augmented images \(x_d\), generated by FTGen to recover domain-specific features from prior datasets, thereby facilitating comprehensive knowledge retention.

This dual-input approach ensures that the model benefits from comprehensive exposure to both historical and contemporary data, promoting a more robust transfer of domain-specific features. he response-based distillation loss—applicable to both \(L_{kd}\) or \(L_{kda}\)—is computed as follows:
\begin{equation}
	\begin{aligned}
		L_{kd}(f^{k-1}, f^k, x) ={} &-\sum_{i\in \mathcal{I}}  \left(f^{k-1}(x_i)\log(f^{k}(x_i))\right.\\
		&\left. + (1-f^{k-1}(x_i))\log(1-f^{k}(x_i))\right)
	\end{aligned}
	\label{kd}
\end{equation}
where each pixel \(x_i\) belongs to the set $\mathcal{I}$ of all pixels in an image \(x\). 
This pixel-wise comparison is particularly suitable for segmentation tasks that demand high pixel-level accuracy.

\textbf{Summary of Advantages}. FTGen is a training-free, selective data augmentation technique. By enabling a clean disentanglement between domain-specific information (magnitude) and anatomical structures (phase), this Fourier-based method offers deeper insights. It focuses on restoring only domain-specific features rather than performing a full reconstruction of old-domain images, thereby avoiding the inclusion of irrelevant textures that may bias knowledge distillation. Moreover, FTGen is model-agnostic, thereby avoiding the introduction of additional parameters or overfitting tied to specific datasets. The generated images support the distillation of representative old knowledge, enabling efficient transfer to the current model. 
As a result, FTGen mitigates retention bias and enhances the comprehensiveness of old knowledge distillation.

\section{Experiments and Results}

\subsection{Experimental Setting}

\subsubsection{Datasets and Pre-processing}
To evaluate the ability of CauAug to handle diverse medical data types, four specialized datasets are used. Each dataset includes multiple domains from unique sources with varied acquisition protocols and equipment. Unless specified, images are resized to \(192 \times 192\) pixels and normalized to  \([0, 1]\). 
(1) \textit{Prostate Dataset}: MRI images from multiple institutions \cite{liu2020shape}, including RUNMC (30 subjects), BMC (30), I2CVB (19), UCL (13), BIDMC (12), and HK (12).
(2) \textit{Hippocampus Dataset}: MRI brain scans \cite{memmel2021adversarial} from Decathlon (195 subjects), Dryad (25), and Harp (68),  undergoing VOI cropping before resizing and normalization.
(3) \textit{Fundus Dataset}: Public multi-site fundus images for optic disc and cup segmentation \cite{wang2020dofe}, including Drishti (101 samples), RIM (159), Zeiss (400), and Canon (400). Images are center-cropped to \(800 \times 800\) pixels around the disc before resizing and normalization.
(4) \textit{Cardiac Dataset}: M\&Ms Dataset \cite{9458279}, focusing on segmentation of cardiac structures (left ventricular endocardium (LV-endo), epicardium     (LV-epi), and right ventricular endocardium (RV)), including Siemens (95 cases), Philips (125), GE (50), and Canon (50).

\subsubsection{Implementation Details}

The segmentation network employed is a 2D-UNet, optimized for medical image segmentation. The weight \(\lambda\), which balances the anatomy causality loss and the domain causality loss in Eq. \ref{total}, is set to \(0.001\). Based on empirical evidence from our previous research \cite{zhu2024boosting}, this \(\lambda\) value proves sufficient for effectively distilling old knowledge. The initial learning rate starts at \(0.0002\) for the first domain dataset and is adjusted to \(0.0001\) for subsequent datasets, with a decay factor of \(0.99\) applied after each training epoch to gradually reduce the learning rate. 
The model is trained on a GeForce RTX 4070 GPU with batch sizes of 4, and each domain dataset undergoes 50 training epochs to ensure sufficient learning. 
Data from each domain is divided into training, validation, and testing sets in ratios of 60\%, 15\%, and 25\% respectively.
The model achieving the best validation performance is selected for final evaluation.
To ensure fair comparisons, all benchmark methods are implemented with identical configuration parameters, including network backbone, learning rates, loss weights (with a similar \(\lambda\)), and data division strategies. Their loss functions are adapted based on either Eq. \ref{AnaAug} or Eq. \ref{kd}, ensuring consistent evaluation criteria across all approaches.

\begin{table*}[!t]
	\centering
	\small
	\caption{
		Comparative analysis of methods demonstrates the superiority of our CauAug in medical image segmentation. “AVG” denotes average accuracy, and “BWT” indicates forgetting. Bold values represent the best performance.
	}
	\label{dataset_comparision}
	\begin{tabular}{l||p{5mm}p{9mm}|p{5mm}p{9mm}|p{5mm}p{9mm}|p{5mm}p{9mm}|p{5mm}p{9mm}|p{5mm}p{9mm}|p{5mm}p{9mm}}
		\toprule
		{Methods}&\multicolumn{2}{c|}{Prostate}&\multicolumn{2}{c|}{Hippocampus}&\multicolumn{2}{c|}{Optic-cup}&\multicolumn{2}{c|}{Optic-disc}&\multicolumn{2}{c|}{LV-endo}&\multicolumn{2}{c|}{LV-epi}&\multicolumn{2}{c}{RV}\\
		  & AVG & BWT &AVG& BWT& AVG & BWT &AVG& BWT& AVG & BWT &AVG& BWT&AVG& BWT\\
		\midrule
		&\multicolumn{14}{c}{Dice Similarity Coefficient (\%)\(\uparrow\)}\\ 
		\midrule
		Joint& 83.70 & / &85.11 & / &82.49 &/ &83.42 & / &88.43 & / &81.03 & / &85.38 & /\\
		GINIPA \cite{ouyang2022causality}& 68.24 & / &57.20 & / &54.74 &/ &61.64 & / &70.55 & / &50.99 & / &55.32 & /\\
		SEQ & 68.03 & -15.42 & 81.82 & -4.50& 73.12 & -12.40 & 73.38 & -16.23& 84.41 & -4.98&66.12 & -18.18 &77.98 & -9.32\\
		MAS \cite{aljundi2018memory} & 65.64 & -15.20 & 80.55 & -5.90& 71.37 & -14.06& 73.43 & -15.39& 83.21 & -5.92&71.83 & -10.02 &80.29 & -4.22\\
		EWC \cite{kirkpatrick2017overcoming} & 62.75 & -18.57& 81.11 & -5.10& 71.86 & -12.66& 73.59 & -15.11 & 84.59 & -4.28&70.46 &  -11.66&75.24 & -10.79\\
		Refresh \cite{wangunified} & 70.76 & -12.10 & 80.71 & -5.61 & 73.10 & -12.50& 73.55&-14.41&83.80&-4.49&74.11& -8.06 &78.09 & -8.40 \\
		KD \cite{li2017learning} & 67.41 & -14.44& 82.27 & -3.27  & 69.01 & -17.21& 74.38 & -14.00& 85.29 & -3.89&73.95 & -7.03 & \textbf{80.97}& \textbf{-3.64}\\
		MIB \cite{cermelli2020modeling} & 67.95 & -15.37 & 82.22 & -3.47& 69.45 & -16.76& 72.68 & -16.27& 85.71 & -3.16&73.27 & -8.05 &76.52 & -9.17 \\
		PLOP \cite{douillard2021plop} & 64.45 & -16.60 & 82.27 & -3.44& 68.60 & -17.45& 71.94 & -17.28&86.41 & -1.60&74.85 & -6.47 &76.52 & -9.17 \\
		TED \cite{zhu2024boosting} & 75.89 & -5.90 & 80.75 & -5.50 & 72.68 & -12.82& 74.31&-13.56&86.06&-1.17&71.34& -10.41 &80.91 & -4.38 \\
		
		CauAug & \textbf{76.83} &\textbf{-5.35}&\textbf{82.79}&\textbf{-1.83} &\textbf{76.23} & \textbf{-7.40}&\textbf{77.71}&\textbf{-9.60}& \textbf{87.64} & \textbf{1.14} &\textbf{78.22} & \textbf{-1.76} &{79.58} & {-5.77}\\
		\midrule
		&\multicolumn{14}{c}{Hausdorff Distance 95 (pixel)\(\downarrow\)}\\ 
		\midrule
		Joint& 17.81 &  / & 4.10 & / & 12.42 & / & 10.24 & /& 8.73 & / & 7.79 & / &19.07 & /\\
		GINIPA& 35.93 & / &17.37 & / &18.20&/ &15.56 & / &42.75 & / &62.22& / &89.82 & /\\
		SEQ & 33.43 & 20.30& 5.99 & 3.28& 24.24 & 13.25& 16.35 & 8.66 & 20.92 & 12.59& 32.04 & 28.53 &19.26 & 4.07 \\
		MAS & 30.10 & 13.59 & 6.88 & 4.28 & \textbf{24.18} & \textbf{12.95}& 17.55 & 10.26& 28.92 & 17.17& 24.31 & 20.21& \textbf{16.65} & \textbf{0.46}\\
		EWC& 37.87 & 23.02 & 5.52 & 2.50 & 25.94 & 13.41  & 16.79 & 9.38 & 22.22 & 8.09& 26.26 & 22.03& 25.92 & 10.77\\
		Refresh & 31.15 & 16.04 & 6.48 & 3.59 & 25.34 & 16.07&18.87&10.53&25.15&16.83& 19.27 &13.59& 23.22 &7.14 \\
		KD &27.88 & 16.16& 5.18 & 2.17  & 25.99 & 16.58& 15.85 & 7.39 & 22.35 & 13.00 & 17.76 & 10.63& {19.20} & 4.85 \\
		MIB& 37.92 & 23.92 & 5.08 & 1.80 & 26.30 & 16.32& 18.31 & 11.04 & 18.88 & 7.19& 21.12 & 14.54& 23.29 & 7.28\\
		PLOP& 34.84 & 21.32 & 5.31 & 2.47 & 26.53 & 16.60& 19.07 & 12.04& 21.51 & 8.06 & 15.68 & 7.48& 20.03 & 6.58\\
		TED&21.44&6.72& 5.85& 2.69 & 24.56 & 16.38 &18.82&10.94&21.50&8.90&22.28&15.28& 22.07 & 4.33\\
		CauAug& \textbf{22.11} & \textbf{7.12} &\textbf{4.92}&\textbf{0.94}& {24.23} & {15.99}&\textbf{13.79}&\textbf{7.03}& \textbf{13.78} & \textbf{2.39}& \textbf{12.90} & \textbf{4.80}& {21.31} & {1.75} \\
		\bottomrule
	\end{tabular}
\end{table*}

\subsubsection{Metrics}

Performance is evaluated using overlap-based and boundary-based metrics: Dice Similarity Coefficient (Dice) and 95\% Hausdorff Distance (HD95) \cite{maier2024metrics}.
Evaluation for each domain is conducted in three steps:
\textbf{i)} Compute Dice or HD95 for all slices of each patient,
\textbf{ii)} Average slice-level scores to obtain a patient-level metric,
\textbf{iii)} Report the overall score as the mean across all patients, ensuring balanced representation.
To evaluate continual learning performance, two additional metrics are adopted: Average Accuracy (AVG) and Backward Transfer (BWT). After training on domain \(D_i\), \(DICE_{i,j}\) denotes the Dice score when testing on dataset \(D_j\). The metrics based on Dice across all test datasets are calculated as follows:

$\bullet$  \textit{Average Accuracy (AVG)}: Reflects the mean Dice across all test datasets and is calculated by:
\begin{equation}
	AVG = \frac{1}{K} \sum_{i=1}^K DICE_{K,i}
\end{equation}

$\bullet$  \textit{Backward Transfer (BWT)}: Serves as an indicator of the model’s extent of forgetting. It is computed by:
\begin{equation}
	BWT = \frac{1}{K-1} \sum_{i=1}^{K-1} (DICE_{K,i} - DICE_{i,i})
\end{equation}
A negative BWT indicates forgetting.

Higher AVG and BWT values based on Dice signify superior model performance. Conversely, when using HD95, lower AVG and BWT values indicate improved efficacy.

\begin{figure}[!h]
	\centering
	\includegraphics[width=0.92\linewidth]{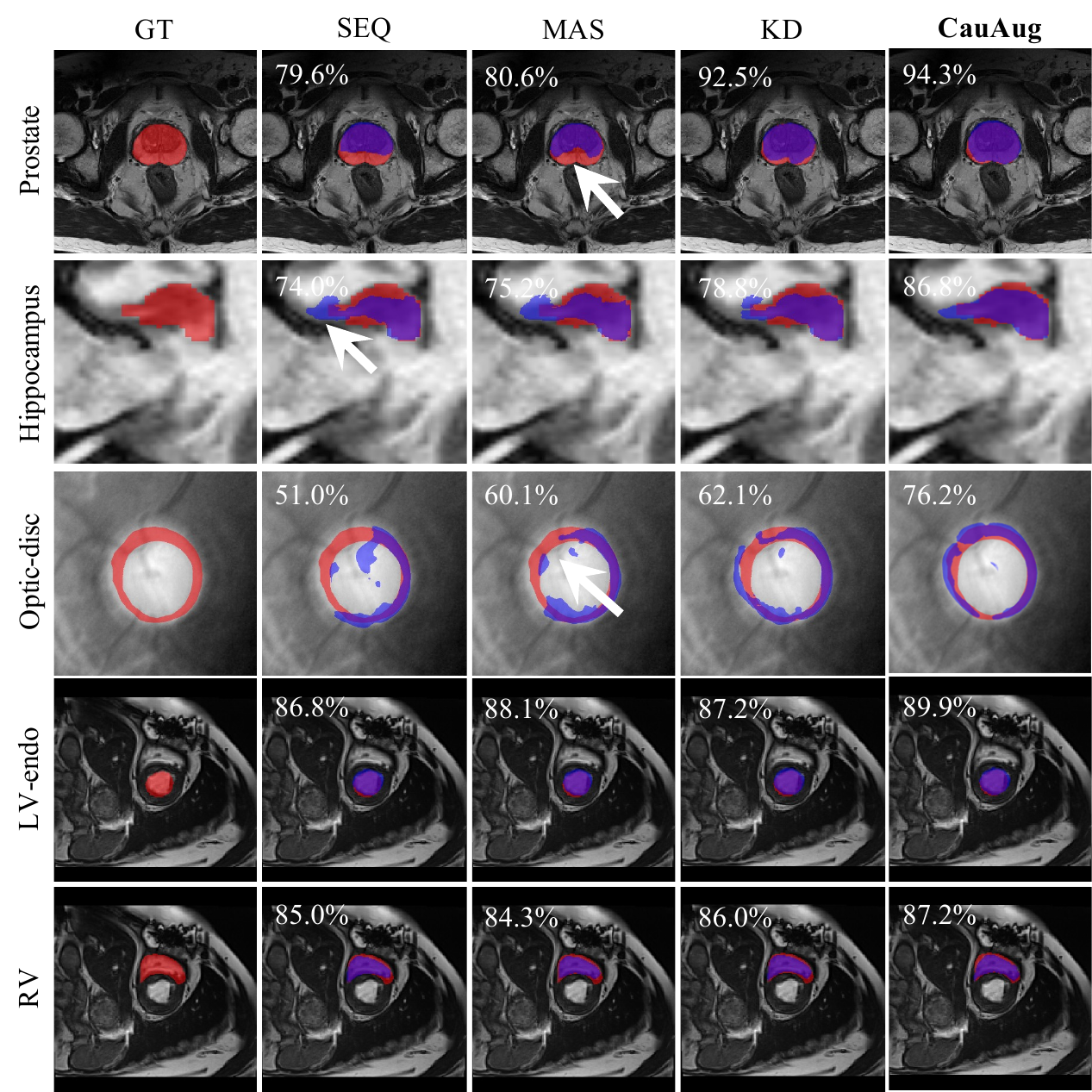}
	\caption{
		Segmentation results on the first domain after training across all domains demonstrate the superior performance of CauAug. Dice scores are shown in the top-left corner.
	}
	\label{result}
\end{figure}
\subsection{Comparison with State-of-the-Art Methods}

\subsubsection{Comparison Methods}

Our CauAug framework is assessed against several continual learning methods:
(1) \textit{Baselines}: 
The Joint setting trains the model on all domains, serving as the upper bound. The SEQ trains the model sequentially on each domain using only the segmentation loss.
Causality-inspired GINIPA \cite{ouyang2022causality} is for single-source domain  generalization.
(2) \textit{Regularization-based Methods}: EWC \cite{kirkpatrick2017overcoming} and MAS \cite{aljundi2018memory} augment losses with penalties based on the importance of parameters to old tasks. Refresh learning \cite{wangunified} sheds outdated information and facilitates the acquisition of new information.
(3)
\textit{Knowledge Distillation Methods}: 
Naive KD \cite{li2017learning} applies a basic knowledge distillation loss. MiB \cite{cermelli2020modeling} addresses semantic drift in background classes. PLOP \cite{douillard2021plop} uses entropy-based pseudo-labeling to reduce forgetting caused by background shift. TED \cite{zhu2024boosting} improves the diversity, accuracy, and stability of old knowledge distillation.

\subsubsection{Quantitative Analysis}
The results in Table \ref{dataset_comparision} demonstrate the significant advantages of our CauAug framework in mitigating catastrophic forgetting. CauAug achieves the highest average Dice scores and the lowest HD95 values, outperforming other state-of-the-art continual learning methods.
(1) \textbf{Prostate}: CauAug improves the average Dice score from 68.03\% to 76.83\%, corresponding to an 8.8\% improvement over the sequential training baseline. Additionally, CauAug shows a significant reduction in forgetting, with a BWT of -5.35\% in Dice, and achieves a robust HD95 performance of 7.12 pixels.
(2) \textbf{Hippocampus}: CauAug achieves the highest Dice and HD95 scores. The near-zero BWT in HD95 indicates almost no forgetting, highlighting CauAug's effectiveness in mitigating catastrophic forgetting.
(3) \textbf{Fundus}: CauAug leads in optic cup and disc segmentation with average Dice scores of 76.23\% and 77.71\%, respectively, outperforming other methods.
(4) \textbf{Cardiac}: CauAug closely approaches the mixed-training upper bound with an average Dice score of 87.64\% in LV-endo segmentation and shows minimal forgetting with a BWT of 1.14\%. It also demonstrates strong resistance to forgetting in the HD95 metric, with a BWT of only 2.39 pixels. In LV-epi segmentation, CauAug achieves the highest average Dice score and the best HD95 BWT value. For RV segmentation, CauAug nearly reaches the highest average Dice performance and demonstrates exceptionally low forgetting in the HD95 metric (a negligible BWT).

\begin{figure}[!h]
	\centering
	\includegraphics[width=0.97\linewidth]{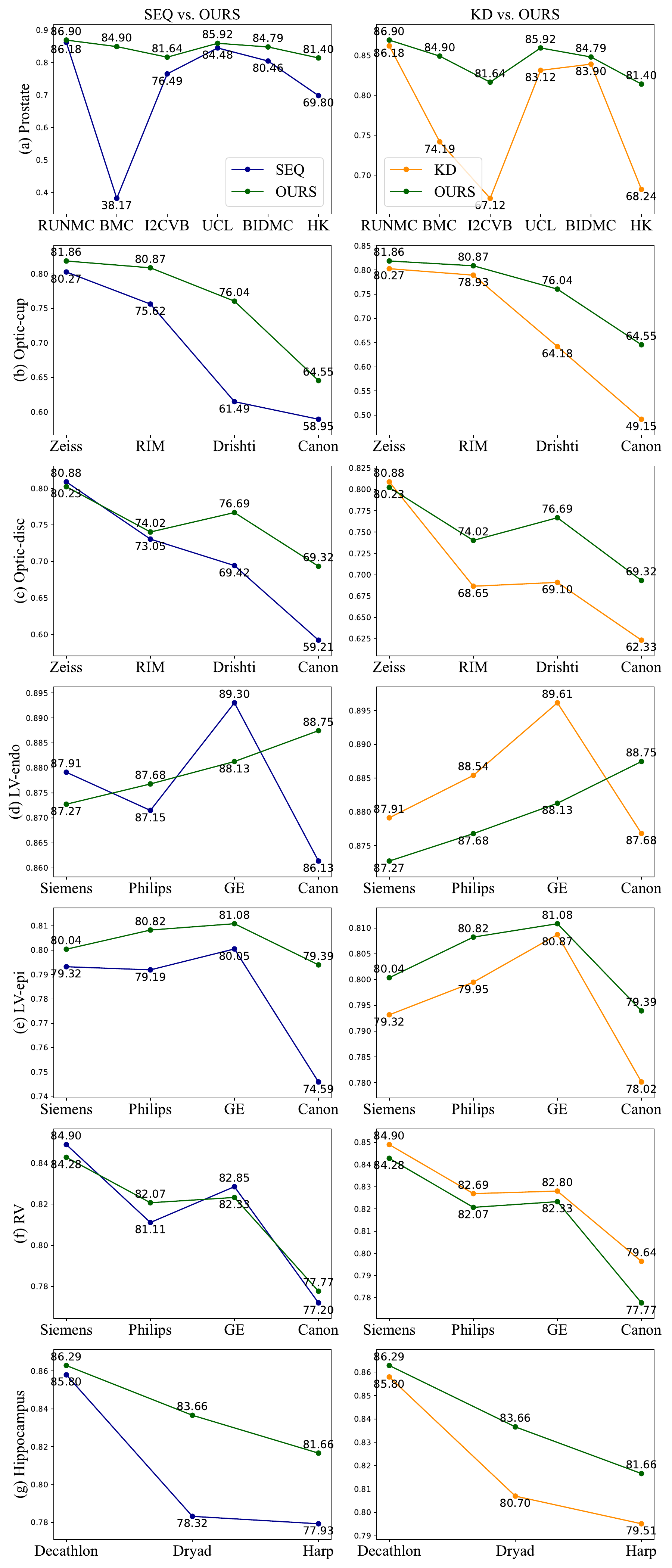}
	\caption{
		Comparative Dice score performance across multiple medical image segmentation datasets demonstrates the efficiency of CauAug in mitigating catastrophic forgetting. CauAug consistently outperforms sequential training (SEQ), which highlights its effectiveness. Its improvement over naive knowledge distillation (KD) indicates that the limitations in Fig. \ref{contributions} (a) and (b) are effectively addressed.
	}
	\label{effectiveness}
\end{figure}

\subsubsection{Qualitative Analysis}
Fig. \ref{result} illustrates the effectiveness of our CauAug framework in mitigating catastrophic forgetting, showing the highest overlap ratio and the most precise segmentation results compared to other methods. 
In prostate segmentation, other methods display under-segmentation at the base of the prostate, whereas CauAug effectively mitigates this issue, achieving a Dice score of 94.3\% and demonstrating robustness in capturing intricate anatomical contours. In the hippocampus segmentation task, CauAug excels in delineating the tip regions, where precise structural definition is crucial. For optic-disc segmentation, CauAug preserves the integrity of the annular structure, which often poses a challenge for other methods. In cardiac segmentation tasks (LV-endo and RV), although all methods show commendable segmentation retention, CauAug consistently achieves superior Dice values. This performance across various anatomical structures and complexities reaffirms the efficacy of our framework.

\begin{table*}[!t]
	\centering
	\small
	\caption{
		A comparative study demonstrates the superior performance of CauAug over other data augmentation methods. 'AVG' denotes overall accuracy; 'BWT' measures forgetting. Bold font indicates the best results.
	}
	\label{augmentations}
	\begin{tabular}{l||p{5mm}p{9mm}|p{5mm}p{9mm}|p{5mm}p{9mm}|p{5mm}p{9mm}|p{5mm}p{9mm}|p{5mm}p{9mm}|p{5mm}p{9mm}}
		\toprule
		Augmentations&\multicolumn{2}{c|}{Prostate}&\multicolumn{2}{c|}{Hippocampus}&\multicolumn{2}{c|}{Optic-cup}&\multicolumn{2}{c|}{Optic-disc}&\multicolumn{2}{c|}{LV-endo}&\multicolumn{2}{c|}{LV-epi}&\multicolumn{2}{c}{RV}\\
		 Dice (\%)\(\uparrow\)	& AVG & BWT &AVG& BWT& AVG & BWT &AVG& BWT& AVG & BWT &AVG& BWT&AVG& BWT\\
		\midrule
		TraAug&61.76&-22.05&82.11&-4.00&34.19&-9.53&32.68&-35.02&88.30&0.95&77.79&-2.18&\textbf{82.70}&\textbf{-2.44}\\
		TraBlur&57.52&-19.46&81.31&-5.11&69.61&-10.71&73.69&-11.49&62.63&-14.32&54.39&-13.73&76.11&-6.87\\
		GIN \cite{ouyang2022causality}& 51.85&-7.55&80.38&-4.23&69.99&-15.64&69.62&-20.25&87.17&-0.64&78.64&-2.75&79.37&-4.79\\
		GINIPA \cite{ouyang2022causality}&52.15&-29.66&81.80&-5.47&67.56&-17.99&66.61&-23.65&82.62&-6.70&68.86&-10.79&72.96&-13.11\\
		DRFR \cite{wang2023enhanced} &61.29&-19.49&81.06&-4.85&75.58&-12.72&73.35&-15.39&\textbf{89.45}&-0.30&75.36&-3.87&80.73&-4.63\\
		CauAug&\textbf{76.83}&\textbf{-5.35}&\textbf{82.79}&\textbf{-1.83}&\textbf{76.23}&\textbf{-7.41}&\textbf{77.71}&\textbf{-9.60}&{87.64}&\textbf{1.14}&\textbf{78.22}&\textbf{-1.75}&{79.58}&{-5.77}\\
		\bottomrule
	\end{tabular}
\end{table*}

\begin{table*}[!t]
	\centering
	\small
	\caption{
		An ablation study demonstrates the enhanced performance of CKNet and FTGen over traditional knowledge distillation. The 'Ana.' shows CKNet’s effect on anatomy causality, while the 'Dom.' shows FTGen’s effect on domain causality.
	}
	\label{ablation}
	\begin{tabular}{p{5mm}p{5mm}||p{5mm}p{9mm}|p{5mm}p{9mm}|p{5mm}p{9mm}|p{5mm}p{9mm}|p{5mm}p{9mm}|p{5mm}p{9mm}|p{5mm}p{9mm}}
		\toprule
		\multicolumn{2}{c||}{Components}&\multicolumn{2}{c|}{Prostate}&\multicolumn{2}{c|}{Hippocampus}&\multicolumn{2}{c|}{Optic-cup}&\multicolumn{2}{c|}{Optic-disc}&\multicolumn{2}{c|}{LV-endo}&\multicolumn{2}{c|}{LV-epi}&\multicolumn{2}{c}{RV}\\
		Ana. & Dom. & AVG & BWT &AVG& BWT& AVG & BWT &AVG& BWT& AVG & BWT &AVG& BWT&AVG& BWT\\
		\midrule 
		\multicolumn{2}{c||}{(Dice\(\uparrow\))} &67.41&-14.44&82.27&-3.27&69.01&-17.21&74.38&-14.00&85.29&-3.89&73.95&-7.03&\textbf{80.97}&\textbf{-3.64}\\
		\checkmark&&72.76&-10.81&80.66&-5.45&71.04&-16.04&73.85&-15.31&\textbf{87.84}&-0.69&77.44&-3.67&80.75&-5.29\\
		&\checkmark&67.17&-14.89&82.13&-3.46&\textbf{76.87}&-4.63&76.04&-9.97&87.48&-0.09&75.52&-4.46&80.66&-4.29\\
		\checkmark&\checkmark&\textbf{76.83}&\textbf{-5.35}&\textbf{82.79}&\textbf{-1.83}&{76.23}&\textbf{-7.41}&\textbf{77.71}&\textbf{-9.60}&{87.64}&\textbf{1.14}&\textbf{78.22}&\textbf{-1.75}&{79.58}&{-5.77}\\
		\midrule
		\multicolumn{2}{c||}{(HD95\(\downarrow\))} &27.88&16.16&5.18&2.17&25.99&16.58&15.85&7.39&22.35&13.00&17.86&10.63&\textbf{19.20}&4.85\\
		\checkmark&&34.34&20.90&5.71&2.49&26.99&19.57&16.02&9.21&\textbf{14.58}&5.38&\textbf{10.22}&\textbf{4.08}&22.11&5.24\\
		&\checkmark&30.22&16.96&\textbf{4.46}&\textbf{0.93}&\textbf{21.27}&\textbf{9.16}&14.87&\textbf{5.71}&15.07&\textbf{0.25}&16.92&6.28&21.67&3.16\\
		\checkmark&\checkmark&\textbf{22.10}&\textbf{7.12}&{4.92}&\textbf{0.94}&{24.22}&{15.98}&\textbf{13.78}&{7.03}&{13.78}&{2.39}&{12.89}&{4.80}&{21.31}&\textbf{1.75}\\
		\bottomrule
	\end{tabular}
\end{table*}

\subsubsection{Dynamic Analysis }

Fig. \ref{effectiveness} demonstrates the dynamic effectiveness of our CauAug in mitigating catastrophic forgetting compared to SEQ and KD. CauAug consistently achieves higher Dice scores, showcasing its robustness in preserving old knowledge as new domains are sequentially integrated. 
The figure tracks how segmentation performance on the initial domain evolves with the sequential integration of new domains. For example, in the prostate segmentation task, performance is tracked on the initial domain, RUNMC, as additional domains are progressively incorporated into training.

\textbf{CauAug vs. SEQ:}
CauAug significantly mitigates catastrophic forgetting in SEQ. In the prostate segmentation dataset, CauAug consistently maintains higher Dice scores across all training stages. Notably, as training progresses to the BMC dataset, SEQ experiences a significant performance drop on the RUNMC domain, decreasing from 86.18\% to 38.17\%. In contrast, CauAug remains stable, with only minor fluctuations, retaining a high Dice score of 84.9\% and surpassing SEQ by 46.73\%. After completing training across all domains, CauAug retains a Dice score of 81.4\% on the RUNMC domain, surpassing SEQ by 11.6\%. CauAug shows similar robustness in optic cup and optic disc segmentation tasks; after the final training on the Canon domain, CauAug outperforms SEQ by 5.6\% and 10.11\% in Dice scores for the optic cup and disc, respectively. In the cardiac segmentation sub-tasks, CauAug demonstrates varying levels of resistance to forgetting. For example, in the LV-endo, although CauAug’s Dice score temporarily drops slightly below SEQ’s after training on the GE domain, it rebounds and ultimately surpasses SEQ upon completion of training on the Canon domain. In the hippocampus segmentation, CauAug maintains its robustness, outperforming SEQ by 3.73\% after training on the Harp domain.

\textbf{CauAug vs. KD:}
CauAug further addresses the limitations of KD, consistently outperforming it across tasks. In the prostate segmentation, CauAug consistently outperforms KD. During the transition to training on the I2CVB dataset, KD’s performance on the RUNMC domain drops from 74.19\% to 67.12\%, whereas CauAug maintains a higher Dice score of 81.64\%, leading KD by a notable 14.52\%. For the optic cup and optic disc, after the final training on the Canon domain, CauAug’s Dice scores continue to surpass KD by 15.4\% and 6.99\%, respectively. In the cardiac segmentation, while the performance difference between CauAug and KD is smaller, CauAug consistently achieves slightly higher Dice scores, generally within a 1\% margin. In the hippocampus segmentation, CauAug consistently outperforms KD, finishing with a 2.15\% lead in Dice score after training on the Harp.

\subsection{Comparison with Other Data Augmentations}

Table \ref{augmentations} demonstrates the advantages of CauAug over other data augmentation strategies in continual segmentation. Four categories are compared: 
(1) traditional methods (TraAug, including brightness, contrast, gamma, and noise adjustments), (2) blur-based techniques (TraBlur, composed of Gaussian and average kernel combinations; and GIN, which uses random convolutions \cite{ouyang2022causality}), (3) causality-based GINIPA \cite{ouyang2022causality}, and (4) Fourier-based DRFR \cite{wang2023enhanced}.
The results indicate that CauAug shows absolute improvements in prostate, hippocampus, and fundus segmentation, as measured by both AVG and BWT. In the cardiac segmentation, CauAug outperforms the blur-based GIN and TraBlur. Compared to GINIPA, our method yields better results, suggesting that causal augmentations designed for generalization may not be as effective in continual tasks. While our approach matches TraAug and DRFR in performance—validating the synergy of blurring and Fourier-based techniques—it also demonstrates broader applicability to other tasks, like hippocampus segmentation.

\begin{table*}[!t]
	\centering
	\small
	\caption{
		The plasticity study highlights CKNet’s enhanced ability to acquire new knowledge from incoming domains. The '+Ana.' column indicates CKNet’s effect on anatomy causality, and '*' denotes improvement over KD. 
	}
	\label{Plasticity}
	\begin{tabular}{c|p{5mm}p{9mm}|p{5mm}p{9mm}|p{5mm}p{9mm}|p{5mm}p{9mm}|p{5mm}p{9mm}}
		\toprule
		&\multicolumn{2}{c|}{Optic-cup}&\multicolumn{2}{c|}{Optic-disc}&\multicolumn{2}{c|}{LV-endo}&\multicolumn{2}{c|}{LV-epi}&\multicolumn{2}{c}{RV}\\
		
		Plasticity Dice (\%)	& KD & +Ana. & KD & +Ana. & KD & +Ana.& KD & +Ana.& KD & +Ana. \\
		\midrule
		Domain 1&80.27&81.83&80.88&80.18&87.91&87.29&79.32&88.09&84.90&84.28\\
		Domain 2&76.92&77.82&81.19&83.19&89.72&88.81&81.63&81.80&87.13&86.76\\
		Domain 3&83.82&85.45&88.18&88.90&85.99&87.12&77.32&78.74&78.47&83.23\\
		Domain 4&86.30&87.23&89.24&89.07&89.23&90.21&78.61&80.16&84.29&84.64\\
		\midrule
		Average&81.83&83.08*&84.88&85.33*&88.22&88.36*&79.22&80.20*&83.70&84.73*\\
		\bottomrule
	\end{tabular}
\end{table*}

\subsection{Ablation Study of CKNet and FTGen}

\subsubsection{Quantitative Analysis}
The ablation results in Table \ref{ablation} highlight the individual contributions of CKNet and FTGen to performance improvement. The analysis considers both the average performance (AVG) and the extent of catastrophic forgetting (BWT).
(1) \textbf{CKNet} enhances average Dice scores in several datasets, including prostate, optic cup, LV-endo, and LV-epi. Although no substantial improvement is observed in the optic disc and RV datasets, CKNet effectively prevents performance degradation, indicating its stabilizing effect. A slight decline in the hippocampus dataset suggests that factors beyond anatomical consistency may contribute to forgetting in this domain. CKNet also consistently demonstrates an anti-forgetting effect in the HD95 metric, aligning with its performance improvements in Dice.
(2) \textbf{FTGen} achieves marked improvements in datasets such as hippocampus and optic disc, where where CKNet alone yielded limited gains. Although FTGen does not improve the RV dataset, it maintains stability without degradation. In the prostate dataset, while FTGen yields a minor decrease in Dice score, it compensates with improved HD95 performance relative to CKNet. Notably, FTGen consistently enhances HD95, as shown by the underlined best performance values.
(3) \textbf{The combination of CKNet and FTGen} delivers superior performance compared to using either component alone. For instance, in the prostate dataset, combining CKNet and FTGen raises the average Dice score from 72.76\% (CKNet alone) to 76.83\%, with a minimal forgetting rate of -5.35\%. Similar improvements are observed in the hippocampus, optic disc, and LV-epi datasets, where the combined approach outperforms each component individually. While no significant enhancement is observed in the RV, the combined performance remains comparable to that of KD. 
\subsubsection{Augmented Images Analysis}
\begin{figure}[!t]
	\centering
	\includegraphics[width=\linewidth]{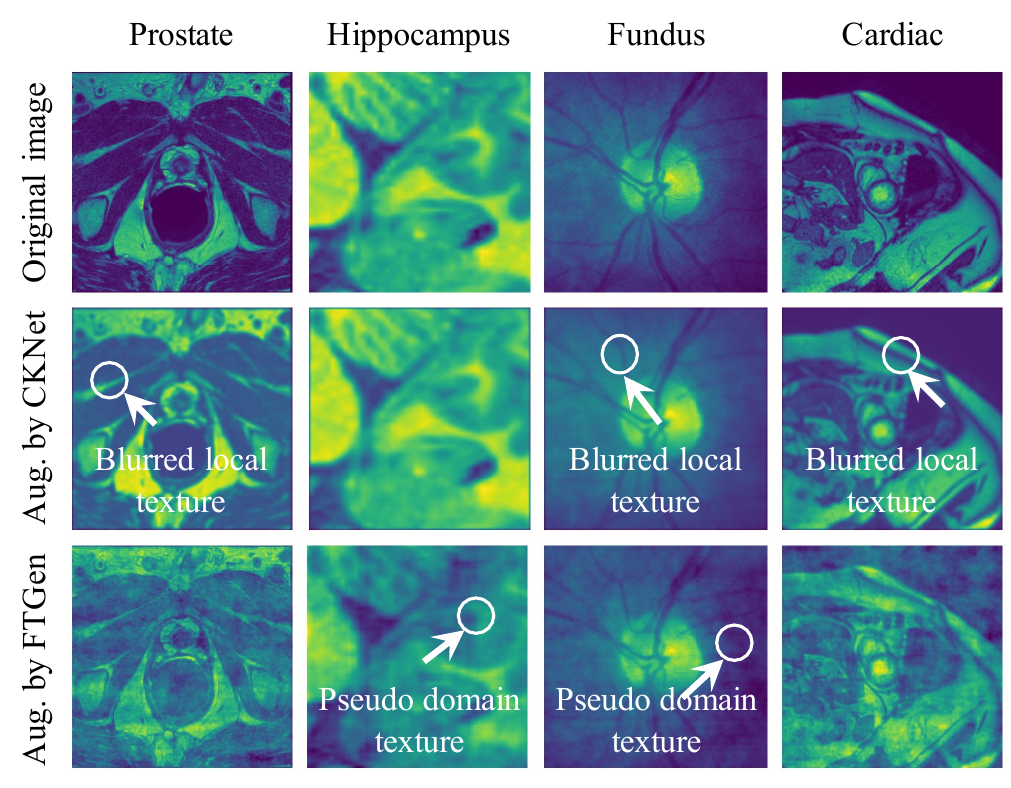}
	\caption{
		Distinct augmentation effects illustrate the interpretability of CKNet and FTGen. CKNet blurs local textures, forcing the model to focus on anatomy. FTGen generates pseudo domain features that simulate previous domain characteristics, promoting comprehensive knowledge retention
	}
	\label{ablation_vis}
\end{figure}

Fig. \ref{ablation_vis} illustrates the distinct effects of our two causality-targeted data augmentation methods. CKNet uniformly blurs local textures, smoothing fine details to enhance the model’s focus on essential anatomical structures. For example, in prostate images, CKNet-induced blurring helps delineate intricate contours, while in fundus images, it directs the model’s learning toward key structural features by reducing irrelevant detail. By contrast, FTGen-augmented images display synthesized textures that simulate aspects of domain knowledge. In hippocampus images, FTGen introduces a subtle softening of local intensities, and in fundus images, it incorporates new, nuanced textures. These pseudo-features enable the model to capture a broader range of domain-specific features, facilitating comprehensive retention of old knowledge. Overall, the distinct augmentation effects not only improve the interpretability of our causal data augmentation techniques but also substantiate their practical benefits in mitigating knowledge biases.

\begin{figure}[!t]
	\centering
	\includegraphics[width=\linewidth]{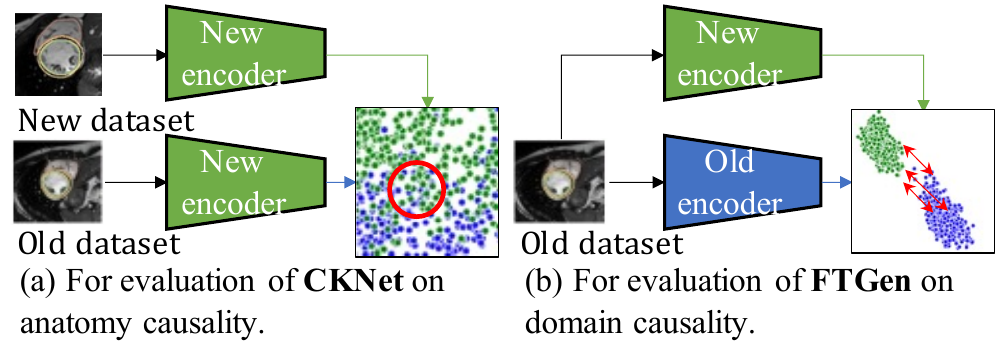}
	\caption{
		Visualizations verify: (a) the generalization of new knowledge, and (b) the comprehensiveness of old knowledge.
	}
	\label{ablation_metrics}
\end{figure}

\begin{figure*}[!t]
	\centering
	\includegraphics[width=\linewidth]{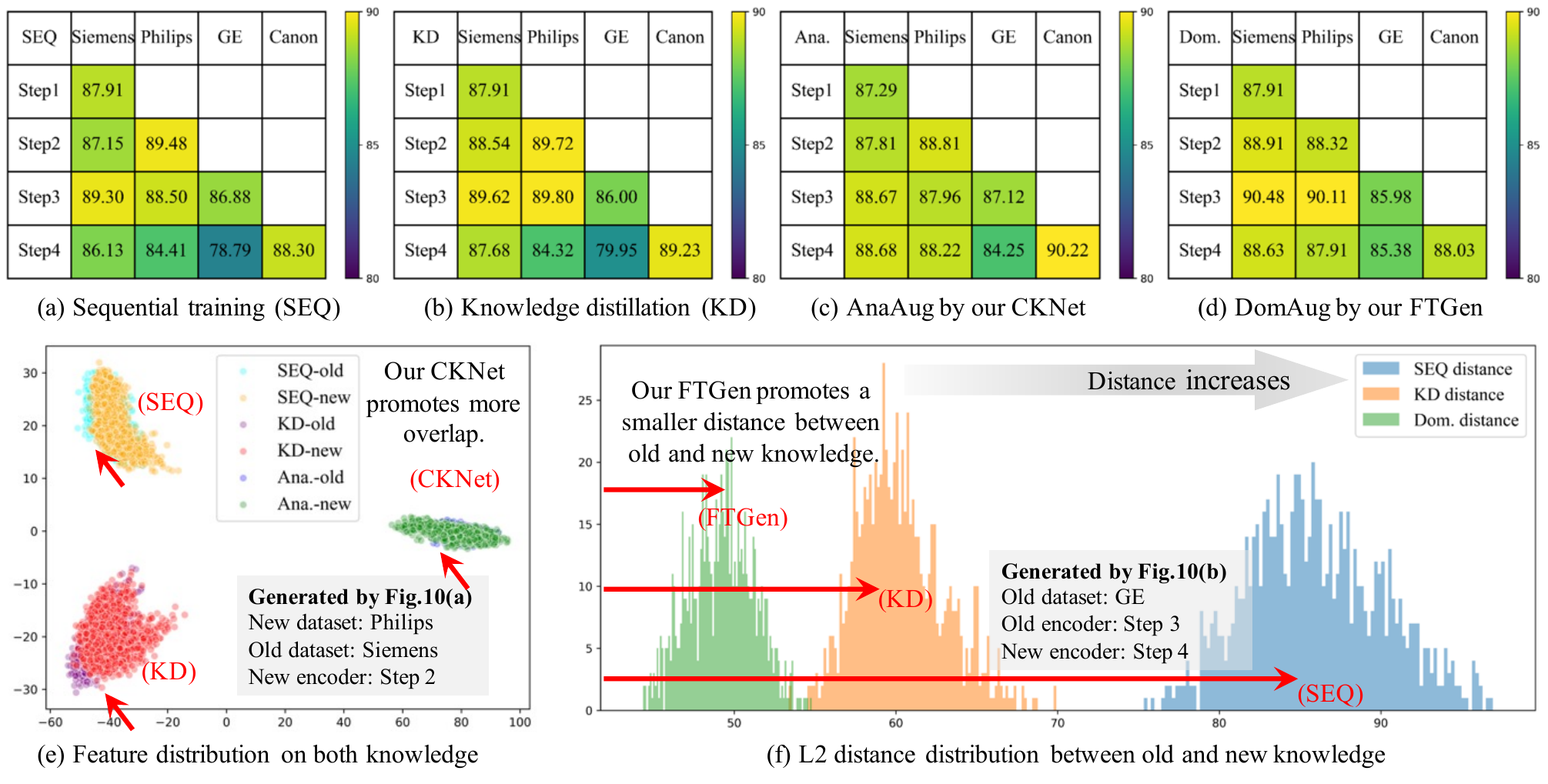}
	\caption{
		Feature distribution analysis illustrates the improved generalization and knowledge comprehensiveness achieved by our proposed CKNet and FTGen. Tables (a), (b), (c) and (d) depict performance changes in the LV-endo dataset during continual training. CKNet is denoted by Ana. for anatomy causality, while FTGen is denoted by Dom. for domain causality. As illustrated in (e), CKNet enhances the generalization of new knowledge, resulting in greater feature overlap compared to SEQ and KD. Differences between new (old) knowledge distributions in (e) arise from the distinct training approaches of each method, allowing exploration of new and old knowledge distributions within each method. As illustrated in (f), FTGen facilitates more comprehensive distillation of old knowledge, resulting in smaller distances between old and new knowledge representations.
	}
	\label{ablation_fig}
\end{figure*}
\subsubsection{Plasticity Analysis}
Table \ref{Plasticity} demonstrates the effectiveness of our proposed CKNet in enhancing the plasticity of the KD. Each row represents the model’s ability to acquire new knowledge when trained on the respective domain, while the “+Ana.” column shows the performance improvements after integrating CKNet. As seen, CKNet boosts the segmentation performance of structures across all four domains (Domain 1–4). These improvements are particularly stable for the optic cup segmentation task. 
The final row’s average (Average) confirms that plasticity improves significantly across all domains during continual learning, validating the effectiveness and plasticity enhancement of CKNet in continual medical image segmentation.
\subsubsection{Features Distribution Analysis}
Fig. \ref{ablation_metrics} employs a feature visualization technique to assess both the generalization of new knowledge and the comprehensiveness of old knowledge during knowledge distillation. This analysis intuitively verifies the perspectives presented in Fig. \ref{contributions} by visualizing feature distributions derived from the encoder of the trained segmentation network. The distributions are reduced to two-dimensional space using Principal Component Analysis (PCA) for clarity. Here, "new encoder" refers to the encoder trained with current domain data, while "old encoder" refers to the encoder from the previous training step. To be specific: (a) CKNet’s generalization is evaluated by inputting both new and old data into the new model and examining the overlap of their feature distributions. The degree of overlap reflects the new model’s ability to incorporate new data while retaining an internal representation of old data. A high degree of overlap suggests that new knowledge generalizes effectively. (b) FTGen’s comprehensiveness is evaluated by comparing feature representations of old data in both the new and old models. A small distance between these feature representations indicates effective retention of old knowledge through distillation.

\textbf{CKNet's Generalization on New Knowledge} is illustrated in Fig. \ref{ablation_fig} through greater overlap in feature distributions. Panels (a), (b), and (c) present the continual learning performance (Dice metric) of sequential training, knowledge distillation, and CKNet on the LV-endo segmentation task, respectively. Initially, the Siemens dataset achieves a Dice value of 87.91\%. After subsequent training on the Philips domain, all three methods experience performance changes on the Siemens dataset. Although the performance values do not vary significantly, Fig. \ref{ablation_fig}(e), as derived using the visualization method shown in Fig. \ref{ablation_metrics}(a), demonstrates that CKNet achieves better overlap between old and new knowledge distributions, validating CKNet’s capability to generalize new knowledge. 

\textbf{FTGen' Comprehensive Distillation on Old Knowledge} is highlighted in Fig. \ref{ablation_fig}. Panels (a), (b), and (d) compare the continual learning performance of sequential training, knowledge distillation, and FTGen on the LV-endo segmentation task,  respectively. At the last step, Fig. \ref{ablation_fig}(e) reveals a closer distance of feature representations between old and new knowledge achieved by FTGen, with significantly shorter L2 distances compared to KD. The mean L2 distance for FTGen is approximately 48, notably lower than KD’s 60, demonstrating FTGen’s role in comprehensive knowledge retention.

\section{Discussion}

\textbf{Limitations \& Future Work.}
(1) Our causal framework is tailored for segmenting anatomical structures and may require refinement for small lesion segmentation. This limitation calls for further research to extend the causality reasoning on medical segmentation tasks.
(2) As a method designed to address domain shifts, CauAug holds potential for application in other fields. In federated learning \cite{nguyen2022federated}, CauAug could facilitate the integration of distributed datasets, and in domain generalization, the blur-based CKNet may enhance performance on unseen data.
(3) Future work will focus on: a) Refining the causal framework for small lesion segmentation by adjusting the causal diagram and developing specific data augmentation methods; b) Exploring the benefits of allowing models to automatically identify causal features.

\textbf{Complementarity} between CKNet and FTGen is clearly demonstrated in Table \ref{ablation}, in which CKNet excels at segmenting high-contrast anatomical structures, while FTGen significantly improves segmentation accuracy in weak-contrast scenarios. Specifically, for the hippocampus dataset characterized by weak contrast, CKNet alone decreases the Dice score from 82.27\% to 80.66\%. However, integrating FTGen compensates for this decrease, leading to a final Dice score of 82.79\%. By contrast, in the strong-contrast prostate dataset, FTGen alone slightly reduces the Dice score from 67.41\% to 67.17\%, but CKNet notably enhances it to 76.83\%.

\textbf{Practical Application.} 
Designed for clinical deployment, our method prioritizes computational efficiency and easy integration. The lightweight, training-free CKNet and FTGen modules are compatible with existing segmentation models and introduce minimal computational overhead. Specifically: (1) CKNet and FTGen together add less than 0.8\% to training-time FLOPs; (2) during inference, both modules are bypassed, ensuring 0\% overhead and preserving the standard 2D U-Net’s computational cost (1,014.8M FLOPs). A potential deployment challenge is ensuring regulatory compliance and validation of adaptive learning systems in clinical settings.

\textbf{Appropriate Experimental Setting.} 
To ensure the reproducibility and fairness of our experiments, we used fixed random seeds, consistent weight initialization, and identical data shuffling procedures for all methods on each dataset. Although varying the task order within the same dataset can influence the absolute performance of different methods, this effect is consistent across all compared methods. Therefore, it does not alter the relative ranking of the methods. Moreover, due to the unique challenges of continual learning, conventional experiments such as hyperparameter sensitivity analysis or task order randomization are particularly difficult in this domain. These challenges mainly include: A lack of established frameworks for analyzing sensitivity to hyperparameters or domain shifts; The high computational cost associated with such analyses; The limited sample sizes of publicly available medical datasets, which restrict multidimensional evaluation.

\textbf{Roadmap to 3D Extension.}
Under the condition of sufficient data availability per domain and adequate computational resources \cite{zhao2023efficient}, 
CauAug can be extended to volumetric data by: replacing all 2D convolutions in CKNet with 3D convolutions, while preserving the random uniform-kernel approach to effectively suppress local-texture confounding; adapting FTGen to perform 3D Fourier-based augmentation on volumetric patches using efficient libraries (e.g., FFTW or cuFFT) with $\mathcal{O}(N \log N)$ computational complexity.

\textbf{Conclusion.} 
The proposed CauAug mitigates knowledge biases in domain continual medical image segmentation from a causal perspective. It introduces the TDAHS, which integrates a domain-continual causal model and a hybrid causal intervention strategy to identify and manage confounders influencing both new and old knowledge. Based on TDAHS, two causality-targeted data augmentation methods are developed: CKNet for enhancing generalization by removing irrelevant textures, and FTGen for improving old knowledge retention by replacing domain-specific features. Extensive experiments demonstrate the superior performance of CauAug over existing continual learning methods. As the first framework to apply causal interventions in this field, CauAug establishes a foundation for future research in causality-driven continual segmentation.

\bibliographystyle{IEEEtran}
\bibliography{references}   

\end{document}